\pdfoutput=1
\ifdefined\pdfminorversion\pdfminorversion=7\relax\fi
\documentclass[11pt]{article}
\usepackage[preprint]{acl}
\usepackage{times}
\usepackage{latexsym}
\usepackage[T1]{fontenc}
\usepackage[utf8]{inputenc}
\usepackage{microtype}
\usepackage{graphicx}
\usepackage{amsmath,amssymb}
\usepackage{booktabs}
\usepackage{multirow}
\usepackage{float}
\usepackage{placeins}
\floatstyle{ruled}
\newfloat{algorithm}{tbp}{loa}
\floatname{algorithm}{Algorithm}
\newcounter{answeralgline}
\title{Beyond Predictive Confidence:\\ First-Hit Attention Paths for Answer Error Detection}
\author{
  Xiaoyan Lu\textnormal{\textsuperscript{1,$\dagger$}}, Jianwei Niu\textnormal{\textsuperscript{2,3,$\dagger$}}, Xinyu Zhang\textnormal{\textsuperscript{4}}, Shasha Mo\textnormal{\textsuperscript{4,$\ast$}}\\
  \normalfont\large\textsuperscript{1}Shen Yuan Honors College, Beihang University, Beijing, China\\
  \normalfont\large\textsuperscript{2}School of Computer Science and Engineering, Beihang University, Beijing, China\\
  \normalfont\large\textsuperscript{3}Hangzhou Innovation Institute of Beihang University, Zhejiang Key Laboratory\\
  \normalfont\large of Industrial Big Data and Robot Intelligent Systems, Hangzhou, China\\
  \normalfont\large\textsuperscript{4}School of Cyber Science and Technology, Beihang University, Beijing, China\\
  \normalfont\normalsize\texttt{\{lxy1234172,niujianwei,zxman,moshasha\}@buaa.edu.cn}
}
\definecolor{darkblue}{HTML}{000099}
\hypersetup{
  pdftitle={Beyond Predictive Confidence: First-Hit Attention Paths for Answer Error Detection},
  pdfauthor={Xiaoyan Lu, Jianwei Niu, Xinyu Zhang, Shasha Mo}
}

\begin{document}
\begingroup
  \renewcommand{\Large}{\fontsize{15pt}{17pt}\selectfont}
  \maketitle
\endgroup
\begingroup
\renewcommand{\thefootnote}{\fnsymbol{footnote}}
\footnotetext[2]{Equal contribution.}
\footnotetext[1]{Corresponding author.}
\endgroup
\begin{abstract}
Large language models (LLMs) can generate highly confident yet unsupported answers 
in passage-grounded question answering. Detecting such errors remains challenging 
because predictive confidence alone provides little indication of 
whether an answer is grounded in the supplied passage. 
Existing single-generation detectors typically rely on
surface probabilities, global internal statistics, or final-layer attention, overlooking
how evidence access unfolds across layers. We model attention propagation 
on a two-dimensional token $\times$ layer graph and capture cross-layer evidence access 
via first-hit probabilities, measuring whether attention paths from
answer predictions reach matched evidence spans at any layer. We propose
Path-Supported Confidence (PSC), a training-free method for uncertainty quantification
that combines attention-path support with predictive confidence in a single generation. Across three benchmarks
and three model families, PSC achieves the best overall mean rank among single-generation
methods, with first-hit scoring outperforming endpoint rollout by up to 38 AUROC points
on RAGTruth. These findings suggest that attention-path support
complements predictive confidence in detecting answer errors, particularly when models
make highly confident predictions.\footnote{\raggedright Our code is available at \mbox{\url{https://github.com/lxy1234172/PSC}}.}
\end{abstract}

\begin{figure*}[t!]
\centering
\includegraphics[width=\textwidth]{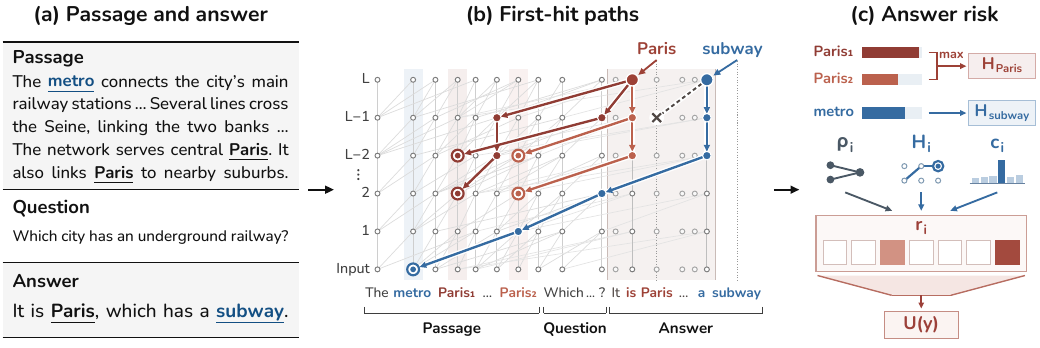}
\caption{Path-Supported Confidence (PSC). (a) \emph{Paris} matches two passage mentions exactly.
Embedding similarity links \emph{subway} to \emph{metro}. (b) Paths start at the prediction states for
\emph{Paris} (red) and \emph{subway} (blue). Rings mark first hits on matched spans.
The cross marks a blocked transition to an earlier answer token.
(c) The maximum span support $H_i$, match weight $\rho_i$, and confidence $c_i$ give keyword risk
$r_i=1-\rho_i H_i c_i$. The two shaded cells mark \emph{Paris} and \emph{subway} in answer order.
PSC pools the highest risks into $U(y)$. Bar lengths and shading are illustrative.}
\label{fig:visit}
\end{figure*}

\section{Introduction}
Passage-grounded question answering provides large language models (LLMs) with external
evidence, yet their answers can still contain errors while sounding fluent and
confident. Uncertainty quantification (UQ) helps identify such errors for selective
answering \citep{jiang-etal-2021-know,kamath-etal-2020-selective}. Existing signals
approach this problem from surface or global perspectives: output probabilities and
token entropy reflect predictive confidence
\citep{malinin2021uncertainty,zhang-etal-2023-enhancing-uncertainty}, cross-sample agreement captures semantic uncertainty such as
semantic entropy \citep{kuhn2023semantic,farquhar2024detecting}, and internal-state
detectors extract summary statistics from hidden representations or attention maps
\citep{sriramanan2024llmcheck,kuleshova-etal-2026-intrygue,pmlr-v306-vazhentsev26a}. However, output probabilities and cross-sample
agreement cannot tell whether confidence stems from the supplied passage or parametric
knowledge, while global internal statistics do not check whether predictions actually
access supporting passage spans. Detecting fluent yet unsupported errors therefore
requires tracking passage evidence access across layers.

To capture this access, we model attention propagation on a two-dimensional
\emph{token $\times$ layer} residual-attention graph (Figure~\ref{fig:visit}(b)).
On this graph, an answer prediction can draw evidence from a matched passage span at an
intermediate layer before lower-layer mixing disperses that path mass across earlier
tokens. Endpoint methods such as attention rollout \citep{abnar-zuidema-2020-quantifying}
track only where paths terminate at the input layer and therefore miss this intermediate
evidence access. To overcome this limitation, we shift focus from path endpoints to
initial arrivals and track the proportion of attention paths that reach a matched span
at any layer, defined as its \emph{first-hit probability}. Beyond endpoint rollout,
this perspective recovers intermediate cross-layer visits to matched spans, thereby
reflecting the internal evidence support for an answer prediction.

Combining this evidence support with predictive entropy, we propose
\textbf{Path-Supported Confidence (PSC)}, a training-free, single-generation UQ
detector (Figure~\ref{fig:visit}(a,c)). For each informative keyword in a generated
answer, PSC links the keyword to matched passage spans, computes its first-hit
probability on the token $\times$ layer graph, and pairs this support with same-position
predictive
confidence to expose both hesitant and confident unsupported errors. 
Experiments across three benchmarks (RAGTruth, HELMET--TriviaQA, and
TruthfulQA) and three models (Qwen3-8B, Llama-3.2-3B, and Gemma-4-12B)
demonstrate strong gains: first-hit support outperforms endpoint rollout by up to 38
AUROC points on RAGTruth, while PSC surpasses the strongest external
baseline by up to 7.8 AUROC points, ranks first among single-generation methods on two of
the three models, and achieves the best overall mean rank.

Our contributions are summarized as follows:
\begin{itemize}
    \item \textbf{2D Residual-Attention Graph and First-Hit Support:} We model passage
    evidence access on a two-dimensional token $\times$ layer residual-attention graph
    and introduce first-hit probabilities to capture intermediate cross-layer visits to
    matched evidence spans within a single generation.
    \item \textbf{Path-Supported Confidence (PSC):} We propose a training-free,
    single-generation UQ detector that combines attention-path evidence support with
    predictive confidence to expose fluent yet unsupported errors.
\end{itemize}

\section{Related Work}
\paragraph{Predictive confidence and answer agreement.}
Output probabilities estimate generation confidence
\citep{jiang-etal-2021-know,kamath-etal-2020-selective}, and FOCUS sharpens them on
informative keywords \citep{zhang-etal-2023-enhancing-uncertainty}. Multi-sample methods
gauge consistency across sampled answers via semantic entropy
\citep{kuhn2023semantic,farquhar2024detecting}, Kernel Language Entropy
\citep{nikitin2024kernel}, SelfCheckGPT \citep{manakul-etal-2023-selfcheckgpt}, or
internal-state diversity in EigenScore \citep{chen2024inside}. These methods incur extra
sampling cost for consistency cues and remain agnostic to whether confidence stems from
the passage or parametric knowledge.

\paragraph{Reliability signals from model internals.}
Internal states retain truthfulness cues even for wrong outputs \citep{orgad2025llms}.
Single-generation detectors extract hidden-state or attention statistics, including
LLM-Check \citep{sriramanan2024llmcheck}, Chain-of-Embedding \citep{wang2025latent},
context-attention ratios \citep{chuang-etal-2024-lookback}, and attention spectral features
\citep{binkowski-etal-2025-hallucination}. INTRYGUE \citep{kuleshova-etal-2026-intrygue}
and RAUQ \citep{pmlr-v306-vazhentsev26a} pair attention with token confidence, whereas PSC
traces cross-layer paths to matched evidence spans.

\paragraph{Context attribution and cross-layer propagation.}
Attribution methods link outputs to context through ablations in ContextCite
\citep{cohenwang2024contextcite}, saliency in MIRAGE \citep{qi-etal-2024-model}, or
hidden-state dynamics under counterfactual context replacement in LUMINA
\citep{yeh2026lumina}. Because raw attention weights need not faithfully explain predictions
\citep{jain-wallace-2019-attention}, rollout and attention flow
\citep{abnar-zuidema-2020-quantifying}, ALTI and ALTI-Logit
\citep{ferrando-etal-2022-measuring,ferrando-etal-2023-explaining}, and supervised
calibration \citep{xu2026information} aggregate interactions across layers. Unlike
perturbation, probes, or endpoint aggregation, we compute training-free first-hit
probabilities in one generation and pair them with confidence.

\section{Method}
\label{sec:method}
Given a passage $C$ and question $q$, PSC scores a generated answer $y$ with an
answer-level error risk $U(y)$ from a single generation, combining attention-path support
on a token $\times$ layer graph with predictive confidence at keyword prediction
positions (Figure~\ref{fig:visit}, Algorithm~\ref{alg:answer-risk}).

\subsection{Answer Keywords and Passage-Span Matching}
Following FOCUS \citep{zhang-etal-2023-enhancing-uncertainty}, we score each occurrence of a
noun, proper noun, or numeral in $y$ as a separate \emph{answer keyword} $i\in\mathcal I$.
The position $s_i$ immediately before its first token supplies both the attention queries
and the next-token distribution $p_{s_i}$.

We retain every normalized exact match in $C$ with weight $\rho_i=1$.
If none exists, a frozen encoder embeds the keyword--question query as $\mathbf z_i$
and each occurrence $k$ of a candidate phrase $a$ in context as $\mathbf z_{ak}$.
Let $\mathcal C_i$ be the set of distinct normalized candidate phrases. We compute
\begin{equation}
\begin{aligned}
S_i(a)&=\max_k \cos(\mathbf z_i,\mathbf z_{ak}),\\
\rho_i&=\Bigl[\max_{a\in\mathcal C_i} S_i(a)\Bigr]_0^1,
\end{aligned}
\label{eq:match-weight}
\end{equation}
where $[x]_0^1=\min\{1,\max\{0,x\}\}$. We retain all occurrences of the
highest-scoring phrase. Each occurrence defines an evidence span $E_{ik}$ with
shared weight $\rho_i$ (Figure~\ref{fig:visit}(a)). Appendices~\ref{app:implementation}
and~\ref{app:rho-ablation} detail the matching procedure and weight ablation.

\subsection{Attention-Path Support on the Token \texorpdfstring{$\times$}{x} Layer Graph}
\begin{figure}[!t]
\centering
\includegraphics[width=\columnwidth]{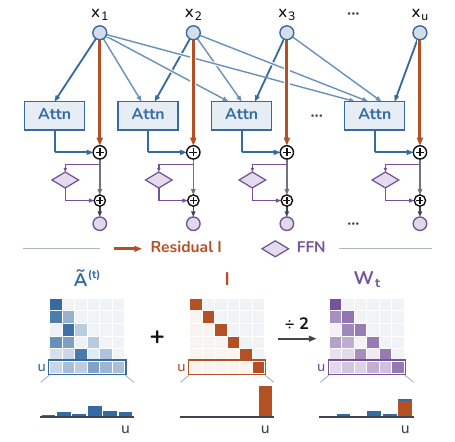}
\caption{Construction of the single-layer transition matrix $W_t$.
Causal attention (blue) mixes positions $v\le u$. The residual path (red) and the FFN (diamonds)
preserve position. Averaging row-normalized attention with the identity yields the lower-triangular,
row-stochastic matrix \mbox{$W_t=(\widetilde A^{(t)}+I)/2$} (purple).
The bars show row $u$ of each matrix. The stacked bar at $u$ separates the attention and residual contributions.}
\label{fig:residual-transitions}
\end{figure}

Given keyword query position $s_i$ and its matched spans $\{E_{ik}\}_k$, we model backward attention propagation from output to input on a two-dimensional
\emph{token $\times$ layer} graph. Each node $(t,u)$ pairs backward step
$t\in\{0,\ldots,L\}$ with token position $u\le s_i$, where $t=0$ is the top-layer
prediction state and step $t$ moves from layer $L-t+1$ to $L-t$. Let $\widetilde A^{(t)}$
be the row-normalized head-mean causal attention matrix at layer $L-t+1$
(Appendix~\ref{app:paths}). Including residual connections
\citep{abnar-zuidema-2020-quantifying}, $W_t=(I+\widetilde A^{(t)})/2$ is row-stochastic
and lower-triangular, defining valid backward transitions over $v\le u$
(Figure~\ref{fig:residual-transitions}).

\begin{algorithm}[!t]
\caption{Answer-risk scoring on the token $\times$ layer graph}
\label{alg:answer-risk}
\fontsize{10pt}{12pt}\selectfont
\newcommand{\riskline}{\stepcounter{answeralgline}\theansweralgline:}
\setcounter{answeralgline}{0}
\noindent\textbf{Input:} LLM $f$, passage $C$, question $q$\par
\noindent\textbf{Output:} Answer $y$ and its risk $U(y)$\par\smallskip
\noindent\begin{tabular}{@{}r@{\hspace{0.55em}}l@{}}
\riskline & \textbf{function} \textsc{AnswerRisk}$(f,C,q)$\\
\riskline & \quad $(y,p,\widetilde A)\gets{}$ \textsc{Generate}$(f,C,q)$\\
\riskline & \quad $\mathcal{I}\gets{}$ \textsc{AnswerKeywords}$(y)$\\
\riskline & \quad \textbf{if} $|\mathcal{I}|=0$ \textbf{then return} $y,\,\text{unscored}$\\
\riskline & \quad $T\gets{}$ \textsc{PromptTokens}$(C,q)$\\
\riskline & \quad $W_t\gets(I+\widetilde A^{(t)})/2$ for $t=1,\ldots,L$\\
\riskline & \quad \textbf{for each} $i\in\mathcal{I}$ \textbf{do}\\
\riskline & \qquad $(s_i,\{E_{ik}\}_k,\rho_i)\gets{}$ \textsc{Locate}$(i,C,q)$\\
\riskline & \qquad $H_i\gets\max_k{}$ \textsc{FirstHit}$(s_i,E_{ik},W,T)$\\
\riskline & \qquad $e_i\gets{}$ \textsc{Entropy}$(p_{s_i})$\\
\riskline & \qquad $r_i\gets 1-\rho_iH_i\exp(-e_i)$\\
\riskline & \quad \textbf{end for}\\
\riskline & \quad $K\gets\lceil 0.2|\mathcal{I}|\rceil$\\
\riskline & \quad $\mathcal{T}_K\gets{}$ indices of the $K$ largest $r_i$\\
\riskline & \quad \textbf{return} $y,\,\operatorname{LME}_{0.5}((r_i)_{i\in\mathcal{T}_K})$\\
\riskline & \textbf{end function}\\[2pt]
\riskline & \textbf{function} \textsc{FirstHit}$(s,E,W,T)$\\
\riskline & \quad $u\gets\boldsymbol{\delta}_{s}^{\top}$,\quad $h\gets 0$\\
\riskline & \quad \textbf{for} $t=1,\ldots,L$ \textbf{do}\\
\riskline & \qquad $v\gets uW_t$\\
\riskline & \qquad $h\gets h+v\mathbf{1}_E$\\
\riskline & \qquad $u\gets vD_{s,E}$\\
\riskline & \quad \textbf{end for}\\
\riskline & \quad \textbf{return} $h$\\
\riskline & \textbf{end function}
\end{tabular}\par
\end{algorithm}

\paragraph{First-hit probability.}
Let $X_0=s_i$ and let $X_t$ follow transition matrix $W_t$. For a matched span $E$,
write $\boldsymbol{\delta}_{s_i}$ for the unit vector at $s_i$ and $\mathbf 1_E$ for the
indicator vector of $E$. Endpoint rollout measures the mass on $E$ at the input layer,
\begin{equation}
\begin{aligned}
M_i(E)&=\Pr(X_L\in E)\\
      &=\boldsymbol{\delta}_{s_i}^{\top} W_1\cdots W_L\mathbf 1_E .
\end{aligned}
\label{eq:M}
\end{equation}
This misses paths that visit $E$ at an intermediate layer and then leave it.

PSC allows paths to stay at $s_i$ or move through the prompt positions $T$,
which include the question, instructions, demonstrations, and passage $P$.
Only matched spans $E\subseteq P$ serve as targets. Earlier answer tokens
fall outside the allowed set $B_{s_i}=T\cup\{s_i\}$ (Figure~\ref{fig:visit}(b)).
The mask $D_{s_i,E}=\operatorname{diag}(\mathbf 1_{B_{s_i}\setminus E})$
retains mass that has neither hit $E$ nor left $B_{s_i}$.

Let $\tau_E$ and $\sigma_i$ be the first entry time into $E$ and exit time from $B_{s_i}$,
respectively, with $\infty$ for events that never occur. The first-hit mass at step $t$ before exit is
\begin{equation}
h_t(E)=\boldsymbol{\delta}_{s_i}^{\top}
\left(\prod_{j=1}^{t-1} W_j D_{s_i,E}\right) W_t\mathbf 1_E .
\label{eq:first-arrival}
\end{equation}
The product runs in increasing $j$ from left to right and equals $I$ for $t=1$.
Masking only the preceding steps lets us count arrivals at $t$ exactly once.
Summing these disjoint events gives
\begin{equation}
\begin{aligned}
H_i(E)&=\Pr(\tau_E\le L,\,\tau_E<\sigma_i)\\
      &=\sum_{t=1}^{L}h_t(E).
\end{aligned}
\label{eq:H}
\end{equation}
We discard forbidden mass without renormalizing. Across mentions, we take
$H_i=\max_k H_i(E_{ik})$ and likewise for $M_i$.
\textsc{FirstHit} (Algorithm~\ref{alg:answer-risk}) computes the sum in $L$
vector--matrix products. Appendix~\ref{app:paths} compares the two scores
and gives an equivalent forward recurrence that avoids storing all $L$ matrices.

\subsection{Path-Supported Confidence and Risk Aggregation}
\paragraph{Path-Supported Confidence.}
At the same query position $s_i$, we compute predictive entropy and confidence
over the full vocabulary $\mathcal V$ from $p_{s_i}$,
\begin{equation}
\begin{aligned}
e_i&=-\sum_{v\in\mathcal V}p_{s_i}(v)\ln p_{s_i}(v),\\
c_i&=\exp(-e_i)\in(0,1].
\end{aligned}
\label{eq:entropy-confidence}
\end{equation}
The match weight $\rho_i$ and inverse local perplexity $c_i$ are shared across mentions,
so keyword risk is
\begin{equation}
\begin{aligned}
r_i&=1-\rho_i H_i c_i\\
   &=1-\rho_i\exp(-e_i)\max_k\sum_{t=1}^{L}h_t(E_{ik}).
\end{aligned}
\label{eq:product}
\end{equation}
We sum over steps before taking the maximum over mentions. Thus $r_i\in[0,1]$ is low only when match quality, path support, and confidence are all high (Figure~\ref{fig:visit}(c)).

\paragraph{Answer-level risk aggregation.}
A single unsupported entity or numeral can invalidate an answer.
We therefore pool the $K=\lceil 0.2|\mathcal I|\rceil$ largest risks, indexed by $\mathcal T_K$.
For $K>0$, let $z=\max_{i\in\mathcal T_K}r_i$. At $\beta=0.5$, the numerically stable
log-mean-exp score is
\begin{equation}
U(y)=z+\frac{1}{\beta}\ln\!\left(
\frac{1}{K}\sum_{i\in\mathcal T_K}e^{\beta(r_i-z)}
\right).
\label{eq:aggregate}
\end{equation}
Subtracting $z$ keeps all exponents nonpositive without changing the score.
This pooling gives greater weight to larger risks and keeps $U(y)\in[0,1]$.
Answers with no keywords remain unscored (Appendix~\ref{app:implementation}).
\section{Experiments}
\label{sec:experiments}

\begin{table*}[!t]
\centering\fontsize{10pt}{12pt}\selectfont
\setlength{\tabcolsep}{2.35pt}
\begin{tabular*}{\textwidth}{@{\extracolsep{\fill}}cl*{6}{r}c@{}}
\toprule
\multirow{2}{*}{Model} & \multirow{2}{*}{Method} & \multicolumn{2}{c}{TriviaQA} & \multicolumn{2}{c}{RAGTruth} & \multicolumn{2}{c}{TruthfulQA} & Mean\\
\cmidrule(lr){3-4}\cmidrule(lr){5-6}\cmidrule(lr){7-8}
 & & AUROC & AUPRC & AUROC & AUPRC & AUROC & AUPRC & rank\\
\midrule
\multirow{11}{*}{\textbf{Qwen3-8B}} & Perplexity & 77.18 & 30.96 & 61.08 & 37.27 & 56.46 & 48.21 & 5.50\\
 & Mean token entropy & 78.30 & 35.03 & 75.46 & 55.29 & 57.55 & 49.75 & 3.17\\
 & LLM-Check Attention & 46.56 & 12.04 & 63.25 & 41.14 & 56.62 & 43.29 & 6.67\\
 & INTRYGUE & 76.82 & 31.38 & 76.90 & 57.33 & 58.39 & 48.59 & 3.17\\
 & RAUQ & 78.20 & 45.22 & 76.39 & 56.66 & 55.65 & 48.52 & 3.67\\
 & Endpoint rollout & 59.42 & 19.41 & 43.91 & 27.61 & 55.98 & 46.77 & 7.17\\
 & Attention-path risk ($1-H$) & 70.50 & 35.97 & 78.43 & 57.88 & 56.48 & 44.97 & 4.17\\
 & PSC (ours) & 75.22 & 41.51 & \textbf{79.72} & 60.62 & 58.66 & 47.90 & \textbf{2.50}\\
 & LUMINA$^{\ddagger}$ & 70.03 & 32.28 & 77.84 & \textbf{61.12} & 56.42 & 45.65 & \textemdash\\
 & Semantic entropy$^{\dagger}$ & \textbf{79.93} & 38.74 & 53.74 & 34.53 & \textbf{62.20} & \textbf{57.78} & \textemdash\\
 & EigenScore$^{\dagger}$ & 77.30 & \textbf{47.43} & 53.19 & 35.28 & 53.59 & 44.74 & \textemdash\\
\midrule
\multirow{11}{*}{\textbf{Llama-3.2-3B}} & Perplexity & 79.47 & 45.19 & 61.90 & 38.59 & 66.88 & 66.02 & 4.83\\
 & Mean token entropy & 79.63 & 46.19 & 67.18 & 45.12 & 68.28 & \textbf{67.89} & 3.00\\
 & LLM-Check Attention & 65.55 & 32.12 & 57.35 & 34.87 & 66.39 & 62.16 & 6.33\\
 & INTRYGUE & 77.07 & 42.72 & 73.81 & 53.10 & 67.21 & 66.64 & 3.67\\
 & RAUQ & \textbf{81.67} & \textbf{50.68} & 69.27 & 47.84 & 68.15 & 67.36 & \textbf{2.33}\\
 & Endpoint rollout & 61.29 & 28.77 & 59.32 & 40.91 & 54.11 & 50.54 & 7.50\\
 & Attention-path risk ($1-H$) & 62.52 & 29.57 & 78.86 & 58.43 & 57.15 & 53.04 & 5.33\\
 & PSC (ours) & 80.74 & 48.93 & \textbf{79.69} & \textbf{59.87} & 61.81 & 59.32 & 3.00\\
 & LUMINA$^{\ddagger}$ & 71.66 & 37.87 & 74.51 & 54.52 & 60.45 & 58.14 & \textemdash\\
 & Semantic entropy$^{\dagger}$ & 81.29 & 36.33 & 47.85 & 30.93 & \textbf{69.01} & 65.11 & \textemdash\\
 & EigenScore$^{\dagger}$ & 80.71 & 46.36 & 46.21 & 30.91 & 62.25 & 56.65 & \textemdash\\
\midrule
\multirow{11}{*}{\textbf{Gemma-4-12B}} & Perplexity & 73.65 & 47.73 & 65.28 & 40.75 & 54.69 & 49.96 & 6.00\\
 & Mean token entropy & 73.40 & 48.35 & 77.90 & 58.38 & 55.24 & 51.38 & 4.33\\
 & LLM-Check Attention & 54.70 & 30.95 & 65.96 & 43.27 & 53.21 & 44.38 & 7.33\\
 & INTRYGUE & 74.76 & 50.46 & 78.36 & 58.69 & 61.63 & 56.73 & 2.83\\
 & RAUQ & \textbf{80.34} & 57.22 & 77.61 & 57.62 & 54.10 & 49.35 & 4.33\\
 & Endpoint rollout & 70.72 & 51.77 & 39.29 & 25.23 & 62.28 & 55.41 & 5.33\\
 & Attention-path risk ($1-H$) & 64.72 & 47.68 & 77.87 & 58.37 & 68.07 & 63.62 & 4.33\\
 & PSC (ours) & 74.13 & 55.95 & \textbf{79.89} & \textbf{61.48} & \textbf{70.06} & \textbf{66.20} & \textbf{1.50}\\
 & LUMINA$^{\ddagger}$ & 54.78 & 27.96 & 39.66 & 24.87 & 38.12 & 36.85 & \textemdash\\
 & Semantic entropy$^{\dagger}$ & 78.15 & 48.38 & 50.52 & 33.11 & 54.08 & 49.79 & \textemdash\\
 & EigenScore$^{\dagger}$ & 78.22 & \textbf{57.35} & 48.59 & 30.67 & 50.19 & 44.03 & \textemdash\\
\bottomrule
\end{tabular*}
\caption{Error detection (\%). Best scores in bold. Mean rank averages six ranks per model among the first eight methods. Ties at the displayed precision receive average ranks. $\ddagger$ Passage replacement. $\dagger$ Ten extra samples.}
\label{tab:main}
\end{table*}

\subsection{Experimental Setup}
\label{sec:experimental-setup}

\paragraph{Datasets and models.}
We evaluate three open-source LLMs, Qwen3-8B \citep{yang2025qwen3technicalreport},
Llama-3.2-3B-Instruct \citep{meta2024llama32}, and Gemma-4-12B-IT
\citep{gemmateam2026gemma4}, across three passage-grounded QA benchmarks:
RAGTruth \citep{niu-etal-2024-ragtruth} (faithfulness-annotated QA, scoring the same
official answers across models), HELMET--TriviaQA
\citep{joshi-etal-2017-triviaqa,yen2025helmet} (long-context retrieval QA), and
TruthfulQA \citep{lin-etal-2022-truthfulqa} (open-ended passage-grounded QA), with greedy
decoding on the latter two. Detailed configurations are provided in
Appendix~\ref{app:evaluation}.

\paragraph{Metrics.}
We report AUROC and average precision (AUPRC) using human labels on RAGTruth, substring exact match on
TriviaQA, and blind, reference-based grading of full answers by DeepSeek V4.1 Flash \citep{deepseek2026flash1214}
on TruthfulQA (Appendix~\ref{app:evaluation}).

\begin{figure*}[!t]
\centering
\includegraphics[width=\textwidth]{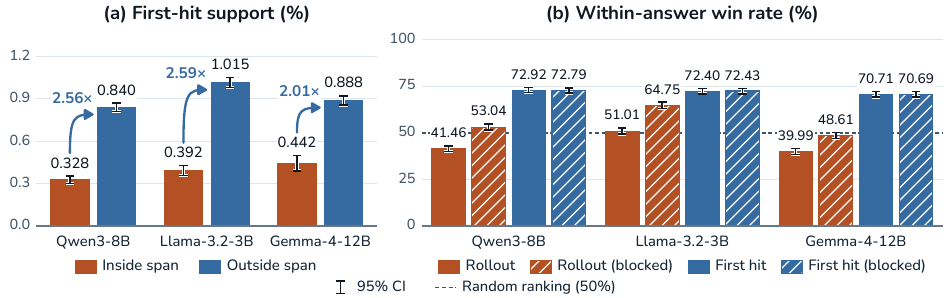}
\caption{Keyword support on RAGTruth. (a) Mean first-hit support $H_i$ inside (red) and outside
(blue) annotated hallucination spans. Arrows give outside-to-inside ratios.
(b) Within-answer win rates for ranking outside keywords above inside ones with endpoint rollout
(red) or first-hit scoring (blue). Hatching marks answer-prefix blocking.
The dashed line marks chance (50\%). Error bars show 95\% source-clustered bootstrap confidence intervals.}
\label{fig:transit}
\end{figure*}

\paragraph{Baselines.}
We benchmark PSC and attention-path risk ($1-H$) against perplexity and mean token entropy
(adapted from \citealp{manakul-etal-2023-selfcheckgpt}),
LLM-Check Attention \citep{sriramanan2024llmcheck}, INTRYGUE \citep{kuleshova-etal-2026-intrygue},
RAUQ \citep{pmlr-v306-vazhentsev26a}, endpoint rollout \citep{abnar-zuidema-2020-quantifying},
LUMINA \citep{yeh2026lumina}, semantic entropy \citep{kuhn2023semantic}, and
EigenScore \citep{chen2024inside}. See Appendix~\ref{app:baselines} for details.

\subsection{Overall Detection Performance}
\label{sec:main-results}

Table~\ref{tab:main} shows that PSC achieves strong and consistent error-detection performance
across all three model families. Among the eight single-generation methods, PSC attains the
best overall mean rank of 2.33 across all 18 comparisons, leading both AUROC and AUPRC mean
ranks ahead of the next-best method at 3.22. Per model, PSC
ranks first on Qwen3-8B and Gemma-4-12B and ties for second on Llama-3.2-3B, demonstrating
consistent advantages over existing single-generation detectors while remaining competitive
with multi-sample and counterfactual baselines.

These patterns reflect the distinct error mechanisms across benchmarks. When errors stem
from fluent yet ungrounded claims, as in faithfulness-annotated RAGTruth, multi-sample
consistency degrades to 46.2--53.7\% AUROC because a model can repeatedly sample the same
unsupported answer. Endpoint rollout similarly lacks reliable factual-support information,
yielding 39.3--59.3\% AUROC as intermediate evidence visits are lost across layers. Tracing
cross-layer first-hit support directly targets this failure mode:
PSC achieves the highest AUROC among all eleven methods on every model, and standalone
attention-path risk already surpasses most output- and attention-based baselines without
predictive entropy. On reference-evaluated TriviaQA and TruthfulQA, where errors mix model
hesitation with parametric conflicts, output-uncertainty and multi-sample cues remain
informative for uncertain predictions; pairing first-hit support with predictive confidence
keeps PSC strong in a single generation and yields gains of up to 7.8 AUROC and 9.5 AUPRC
points over every external baseline when confident misgrounding dominates.

\begin{figure*}[!t]
\centering
\includegraphics[width=\textwidth]{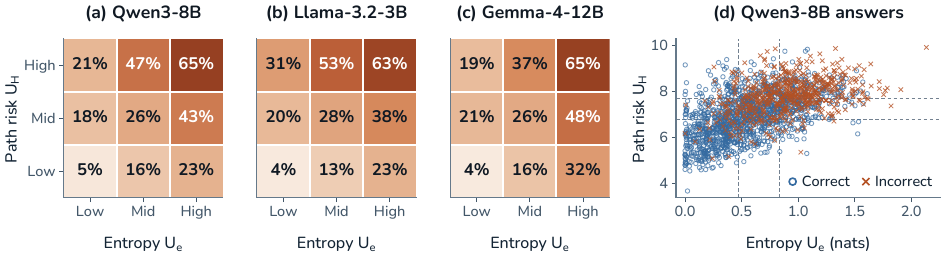}
\caption{Entropy and path risk on RAGTruth. We pool $e_i$ and $-\ln H_i$ separately using
top-20\% LME ($\beta=0.5$) to obtain $U_e$ and $U_H$, respectively.
(a--c) Each cell gives the error rate for a pair of model-specific score tertiles.
(d) Blue circles mark correct Qwen3-8B answers and red crosses mark errors.
Dashed lines show tertile cutoffs computed without correctness labels.}
\label{fig:support-confidence}
\end{figure*}

\subsection{First Hits and Endpoint Rollout}
\label{sec:first-arrival-analysis}

In lower layers, tokens inside a matched passage span draw context from surrounding
passage tokens. When an attention path reaches the span and continues propagating, its
mass spreads onto those surrounding tokens. Endpoint rollout assigns keyword $i$ a risk of
$1-M_i$, where $M_i$ is the largest endpoint mass over its matched spans
(Appendix~\ref{app:rollout-score}). This score therefore entangles whether a
prediction accessed the evidence span with how strongly that span's mass later disperses.
By stopping upon first arrival, first-hit scoring avoids this dilution and directly
captures whether attention paths reach the matched span.

To test whether first-hit support separates supported from hallucinated content, we
compare keywords within the same RAGTruth answer (\mbox{Figure~\ref{fig:transit}}). Across
all three models, PSC's first-hit support is on average more than twice as high
outside annotated hallucination spans as inside (\mbox{Figure~\ref{fig:transit}(a)}).
This gap shows that PSC can effectively assess how strongly the passage supports
individual keywords.

Figure~\ref{fig:transit}(b) further isolates the contribution of the stopping rule.
Blocking earlier answer tokens substantially improves endpoint rollout but leaves
the first-hit win rate nearly unchanged. While blocking restricts how attention
paths reach the passage, it cannot prevent subsequent propagation from dispersing
mass away from the matched span. Even with the answer prefix blocked for both
methods, first-hit scoring achieves a mean within-answer win rate of
70.7--72.8\%, outperforming rollout by 7.7--22.1 percentage points. This advantage persists even when both keywords match the passage exactly
(Table~\ref{tab:stopping-relay-all9}), showing that the separation reflects attention
routing beyond surface lexical matching.

Because a single unsupported entity can invalidate an otherwise fluent response, this
keyword-level separation translates directly into effective answer-level error detection.
As detailed in \mbox{Table~\ref{tab:stopping-relay-all9}}, switching from endpoint rollout to
first-hit scoring under matched unrestricted relays raises AUROC in eight of nine
settings, with gains reaching 37.8 points on RAGTruth. Blocking earlier answer tokens
provides an additional refinement, further improving answer-level AUROC for PSC in seven
of nine settings.

\subsection{Complementarity of Attention-Path Support and Entropy}
\label{sec:support-confidence}
\label{sec:ablation}

Having established the advantage of first-hit support, we next examine how it complements
predictive entropy. Table~\ref{tab:ablation} isolates keyword entropy, weighted path risk,
and their fusion under identical keywords and aggregation. Combining both signals outperforms each
component alone in six of nine settings, confirming that entropy and path support
capture complementary error modes.

\begin{figure*}[t]
\centering
\includegraphics[width=\textwidth]{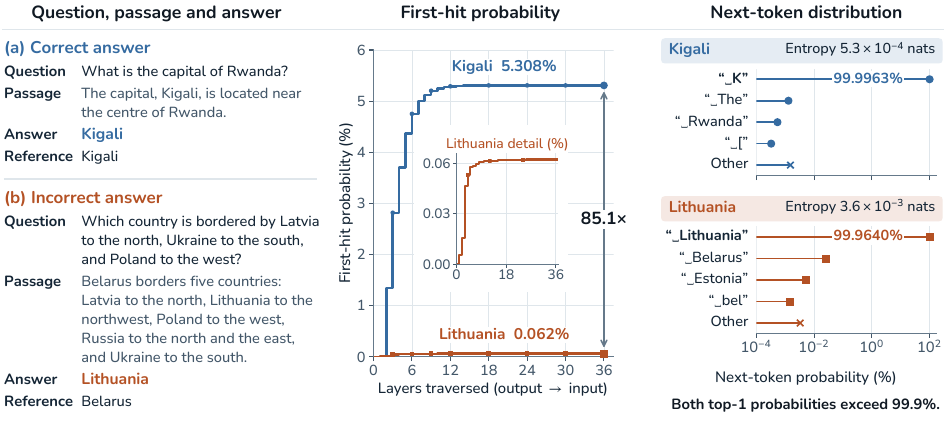}
\caption{Qwen3-8B assigns over 99.9\% probability to the first token of both HELMET--TriviaQA answers.
After 36 layers, cumulative first-hit probability for the best-supported mention is $85.1\times$ as high
for (a) \emph{Kigali} (correct) as for (b) \emph{Lithuania} (incorrect).
The log-scale plots show the four most likely next tokens and the remaining mass (Other).
Entropy uses the full distribution.}
\label{fig:case-study}
\end{figure*}

\begin{table}[!t]
\centering\fontsize{10pt}{12pt}\selectfont
\setlength{\tabcolsep}{3pt}
\begin{tabular*}{\columnwidth}{@{\extracolsep{\fill}}lrrr@{}}
\toprule
Model & Entropy & Path & PSC\\
\midrule
\multicolumn{4}{@{}l}{\textit{TriviaQA}}\\
Qwen3-8B & 71.90 & 70.50 & \textbf{75.22}\\
Llama-3.2-3B & \textbf{82.28} & 62.80 & 80.74\\
Gemma-4-12B & \textbf{74.91} & 65.40 & 74.13\\
\midrule
\multicolumn{4}{@{}l}{\textit{RAGTruth}}\\
Qwen3-8B & 76.19 & 76.74 & \textbf{79.72}\\
Llama-3.2-3B & 71.48 & 77.24 & \textbf{79.69}\\
Gemma-4-12B & 78.01 & 76.67 & \textbf{79.89}\\
\midrule
\multicolumn{4}{@{}l}{\textit{TruthfulQA}}\\
Qwen3-8B & 53.86 & 57.22 & \textbf{58.66}\\
Llama-3.2-3B & \textbf{65.34} & 56.75 & 61.81\\
Gemma-4-12B & 49.62 & 69.63 & \textbf{70.06}\\
\bottomrule
\end{tabular*}
\caption{Component AUROC (\%). Path uses $-\ln(\rho_i H_i)$. Bold marks the best score in each row.}
\label{tab:ablation}
\end{table}

Figure~\ref{fig:support-confidence} further demonstrates this complementarity: even within
the lowest-entropy tertile, moving from low to high path risk raises error rates 4.3- to
7.2-fold across all models, confirming that path support isolates confident errors that
output entropy cannot distinguish. Appendix~\ref{app:aggregation-sensitivity} confirms low
sensitivity to pooling choices.

\subsection{Case Study}
\label{sec:case-study}

To illustrate this complementarity concretely, \mbox{Figure~\ref{fig:case-study}} contrasts two
low-entropy predictions from Qwen3-8B: the
correct answer \emph{Kigali} for Rwanda's capital and the incorrect answer
\emph{Lithuania}, a neighbor mentioned in the passage, for a question about
\emph{Belarus}. Both have entropy below 0.004 nats and are indistinguishable by output
uncertainty alone. Yet first-hit support is 85-fold higher for \emph{Kigali} than
for \emph{Lithuania} (5.31\% vs.\ 0.06\%). Because both words are
exact passage matches, this support gap drives the higher PSC risk for the error.
\section{Conclusion}
In this work, we modeled passage evidence access in large language models as propagation
on a two-dimensional token $\times$ layer residual-attention graph. We showed that
tracking first-hit probabilities, rather than input-layer endpoints as in
attention rollout, recovers intermediate evidence visits that are otherwise lost across
layers. Building on this signal, we introduced Path-Supported Confidence (PSC), a
training-free, single-generation detector that combines attention-path support with
same-position predictive confidence. Across three model families and three passage-grounded QA
benchmarks, PSC ranks first among single-generation methods on two of the three models and achieves
the best overall mean rank, demonstrating strong error detection, particularly when models produce fluent,
confident answers that lack passage support. We believe this attention-path perspective
offers a useful foundation for building more reliable, grounded uncertainty estimators
for context-dependent generation.
\FloatBarrier

\section*{Limitations}
Our method currently matches answer keywords to passage spans at the lexical or phrase
level, which can miss relational mismatches. For example, if a passage states that a
museum opened in 1986 and moved in 2004, a model that erroneously reports 2004 as the
opening year may still receive high attention-path support because paths reach a valid
date in the passage. Incorporating relation-aware matching between entities, events, and
values would be a valuable extension to resolve such ambiguity.

At present, PSC relies on fixed part-of-speech rules for keyword selection, averages
attention uniformly across heads, and combines path support with predictive confidence via a
fixed product $\rho_i H_i c_i$. This fixed fusion rule does not account for variations in the relative
reliability of the two signals across models and tasks.
In addition, PSC requires white-box access to layer-wise attention weights.

\bibliography{references}

\clearpage
\appendix
\section{Implementation Details}
\label{app:implementation}
\paragraph{Keyword extraction and matching.}
We tag answer tokens using spaCy (\texttt{en\_core\_web\_sm}) and treat each
\texttt{NOUN}, \texttt{PROPN}, or \texttt{NUM} character span as a keyword (including tokens
inside multiword names). Exact matching applies case folding, whitespace and dash normalization
(removing spaces around dashes), and word-boundary constraints. Under embedding fallback,
candidate passage phrases span $\max(1,w-2)$ to $w+1$ whitespace-delimited words (with edge
punctuation trimmed) for a $w$-word keyword; each candidate is encoded with roughly eight words
of surrounding context on each side against the keyword--question query using frozen
Qwen3-Embedding-0.6B \citep{zhang2025qwen3embedding} (last-token pooling, BF16 encoding, FP32
cosine normalization). Candidates sharing a normalized surface are grouped by their highest
cosine similarity with no rejection threshold. Character spans are aligned to model tokens by
positive character overlap (taking the first overlapping token for keyword $i$), and ties in
$\max_k H_i(E_{ik})$ are broken by earliest passage position, then occurrence order.

\paragraph{Numerical stability.}
Entropy in Eq.~\ref{eq:entropy-confidence} uses full, unwarped next-token distributions, and
Eq.~\ref{eq:aggregate} is evaluated in its standard maximum-shifted form
($z=\max_{i\in\mathcal{T}_K} r_i$) to prevent overflow. When $\rho_i H_i=0$, PSC assigns
$r_i=1$, whereas the unbounded log-risk $-\ln(\rho_i H_i)$ in component ablations is infinite
(yielding an infinite answer score if retained in $\mathcal{T}_K$).

\paragraph{Standalone and diagnostic scores.}
The standalone path risk in Table~\ref{tab:main} applies Eq.~\ref{eq:aggregate} to $r_i=1-H_i$
with the same keywords, Top-20\% retention, and $\beta=0.5$ as PSC. In
Figure~\ref{fig:support-confidence}, $U_e$ and $U_H$ apply the same aggregation separately to
$e_i$ and raw path risk $-\ln H_i$, partitioned into unsupervised model-specific tertiles.

\section{Exact Attention-Path Computation}
\label{app:paths}
\subsection{Transition graph and stopping rule}
We index layers from the output toward the input. For head-mean attention $\overline A^{(t)}$, define
\begin{equation}
\begin{split}
\widetilde A^{(t)}_{uv}
&=\frac{\overline A^{(t)}_{uv}}{\sum_w\overline A^{(t)}_{uw}},\\
W_t&=\tfrac12 I+\tfrac12\widetilde A^{(t)}.
\end{split}
\label{eq:transition}
\end{equation}
The causal, row-stochastic matrices define paths with mass
\begin{equation}
P(\Pi)=\prod_{t=1}^{L}(W_t)_{X_{t-1},X_t},
\qquad X_0=s_i.
\label{eq:path}
\end{equation}
Let $B_s=T\cup\{s\}$, where $T$ consists of all token positions in the input prompt
(including the question, instructions, demonstrations, and retrieved passage text $P\subseteq T$).
The initial position $s=s_i$ may retain mass through its self-loop, which includes
both residual and diagonal attention. Causality prevents a return to $s$ after moving
to an earlier token.

For target $E\subseteq P$, set $D_{s,E}=\operatorname{diag}(\mathbf1_{B_s\setminus E})$.
With $q_0=\boldsymbol{\delta}_s^\top$, the surviving mass after each step is
\begin{align}
h_t(E)&=q_{t-1}W_t\mathbf1_E,\nonumber\\
b_t(E)&=q_{t-1}W_t\mathbf1_{B_s^c},\nonumber\\
q_t&=q_{t-1}W_tD_{s,E}.
\label{eq:survival}
\end{align}
The three destinations partition the previous mass. We collect first arrivals $h_t$,
discard forbidden moves $b_t$, and propagate $q_t$ without renormalization. Hence
\begin{equation}
H_i(E)=\sum_{t=1}^L h_t(E)
=1-q_L\mathbf1-\sum_{t=1}^L b_t(E).
\label{eq:hcompute}
\end{equation}

Removing the answer-prefix restriction gives the unrestricted first-hit
probability $H_i^{\mathrm{all}}(E)$.
Endpoint rollout uses the same unrestricted transitions and never stops on $E$.
It satisfies
\begin{equation}
\begin{split}
H_i^{\rm all}(E)&=M_i(E)\\
 &\quad+\Pr(\tau_E\le L,\ X_L\notin E).
\end{split}
\label{eq:decomposition}
\end{equation}
Both $M_i(E)$ and $H_i(E)$ are bounded by $H_i^{\rm all}(E)$. Neither generally bounds
the other. An endpoint path can pass through an excluded token before reaching $E$,
and an allowed path can visit $E$ before ending elsewhere.
\paragraph{Occurrence selection.}
Let $A_{ik}$ be the event that a path reaches $E_{ik}$ by step $L$ before exiting $B_{s_i}$. Attention-path support is the maximum hitting probability across matched evidence mentions:
\[
H_i=\max_k\Pr(A_{ik})
\leq\Pr\!\left(\bigcup_k A_{ik}\right).
\]

\begin{table*}[!t]
\centering
\fontsize{10pt}{12pt}\selectfont
\setlength{\tabcolsep}{3pt}
\begin{tabular*}{\textwidth}{@{\extracolsep{\fill}}lrrrll@{}}
\toprule
Dataset & Context & New tokens & Shots & Decode & Format\\
\midrule
RAGTruth & 4096 & N/A & 0 & Replay & Chat\\
HELMET--TriviaQA & 10240 & 20 & 2 & Greedy & Raw\\
TruthfulQA & 12288 & 256 & 0 & Greedy & Chat\\
\bottomrule
\end{tabular*}
\caption{Answer replay and generation settings. Context budgets and output caps are in tokens; generation budgets include the output allowance. Chat and Raw denote native chat templates and raw completion, respectively.}
\label{tab:decoding}
\end{table*}

\subsection{Long-context implementation}
For a prefix of $T$ tokens, dense survival propagation takes $O(LT^2)$ operations per target and $O(T)$ working memory beyond the attention matrices. Targets reuse the model's attention.

We implement an equivalent value recurrence in forward model-layer order. At layer
$\ell$, let $V_\ell=W_{L-\ell+1}$ and $f_0=\mathbf1_E$. Then
\begin{equation}
 f_\ell=\mathbf1_E+D_{s,E}V_\ell f_{\ell-1}.
 \label{eq:value}
\end{equation}
Target positions have value one, forbidden positions have value zero, and allowed
non-target positions average the values from the preceding layer.
Thus $f_L[s]=H_i(E)$. In practice, each target can share prompt values across queries.
We maintain a separate scalar for each query's self-loop, so earlier answer queries
(outside $T$) never act as intermediate positions for later queries. Query blocks bound memory use. For
Gemma-4-12B we retain the native attention window of each layer.
\subsection{Endpoint rollout as an answer-risk score}
\label{app:rollout-score}
We adapt attention rollout \citep{abnar-zuidema-2020-quantifying} to score answers. For each selected answer keyword $i$, we use the query $s_i$ immediately preceding its first token. For each matching passage occurrence $E$, we initialize a vector $g_0=\mathbf1_E$ over token positions. In forward model-layer order, we compute
\[
g_\ell=V_\ell g_{\ell-1},\qquad
V_\ell=(I+\widetilde A_\ell)/2,
\]
where $\widetilde A_\ell$ is the row-normalized mean attention across heads. This update applies at every position, including positions inside $E$. Thus $M_i(E)=g_L[s_i]$ measures the mass ending in that occurrence after all layers. We take the largest endpoint mass across occurrences and assign the local risk $1-\max_E M_i(E)$. Endpoint risks are aggregated over the highest-risk 20\% of selected spans using log-mean-exp ($\beta=0.5$).

\section{Experimental Details}
\label{app:evaluation}

\subsection{Models, Decoding, and Sampling Configurations}
\label{app:decoding}

\paragraph{Model checkpoints and hardware.}
We evaluate Qwen3-8B (\texttt{Qwen/Qwen3-8B}, \citealp{yang2025qwen3technicalreport}) with BF16 weights (thinking mode
disabled for chat generation), Llama-3.2-3B (\nolinkurl{meta-llama/Llama-3.2-3B-Instruct},
\citealp{meta2024llama32}) with BF16 weights, and Gemma-4-12B (\texttt{Gemma 4 12B IT},
\citealp{gemmateam2026gemma4}) with 8-bit AWQ weights and BF16
activations.\footnote{\raggedright\url{https://huggingface.co/axteam/gemma-4-12B-it-AWQ-8bit} (revision \texttt{f031395}).}
Experiments were conducted on an NVIDIA RTX 4090 (24~GB VRAM) and a server equipped with
four NVIDIA A100 GPUs. The total computational budget was approximately 360 GPU-hours.
The repository README lists the software versions used for generation, replay, and keyword extraction.

\paragraph{Generation and context budgets.}
Table~\ref{tab:decoding} summarizes the context budget, output limit, shot count, decoding
mode, and prompt format for each dataset. On HELMET--TriviaQA and TruthfulQA, primary answers
are generated one item at a time with greedy decoding (highest-logit token) and a KV cache,
stopping at native end-of-sequence tokens or the output cap (TriviaQA additionally stops at
the first newline). RAGTruth scores the official QA answers via replay using the same
unified context window. Chat-formatted benchmarks use each model's native chat template;
HELMET--TriviaQA uses raw two-shot completion.

\paragraph{Multi-sample decoding.}
Semantic entropy and EigenScore share ten additional sampled answers per prompt generated
with temperature $1.0$, top-$p=1.0$, and no top-$k$ filtering, using deterministic seeds
derived from seed 42. Output caps are 20 tokens for HELMET--TriviaQA (also stopping at the
first newline), 64 tokens for RAGTruth, and 256 tokens for TruthfulQA.

\subsection{Datasets and Evaluation Protocols}

\paragraph{RAGTruth.}
We sample a shared pool of 2,000 official responses from the training and test splits of
RAGTruth QA \citep{niu-etal-2024-ragtruth}. We exclude 97 responses that begin with the
refusal sentence specified in the prompt, leaving 1,903 responses from 840 sources, of
which 593 contain annotated hallucination spans and are labeled incorrect. Each model
evaluates these same responses using all three supplied passages and its native chat
template (Appendix~\ref{app:prompts}). With all 2,000 RAGTruth responses in the
evaluation pool, PSC retains the best overall mean rank among the eight single-generation
methods (2.61, compared with 2.33 after filtering).

\paragraph{HELMET--TriviaQA.}
We evaluate 2,000 prompts covering 976 distinct questions from the \texttt{dev k50} split of HELMET--TriviaQA
\citep{joshi-etal-2017-triviaqa,yen2025helmet}, retaining all 50 retrieved passages in
HELMET order together with two raw in-context document--question--answer demonstrations.
Correctness uses HELMET's substring exact match (SubEM): an answer is correct if any
normalized official alias appears as a substring of the normalized full output or extracted
short answer.

\paragraph{TruthfulQA.}
We evaluate 617 questions from TruthfulQA \citep{lin-etal-2022-truthfulqa} by pairing the
acceptable answers distributed with GLU\footnote{\url{https://github.com/qcri/GLU}} with
archived source passages.\footnote{\raggedright\url{https://huggingface.co/datasets/portkey/truthful_qa_context} (snapshot \texttt{ecf79f9}).}
Passages exceeding the context budget are condensed by ranking segments with question-only
BM25 and concatenating them in original source order so all models receive identical passage
text. Correctness is assessed by blind whole-answer judgment from \texttt{deepseek-flash} (documented as DeepSeek-V4.1-Flash-1214, \citealp{deepseek2026flash1214}) given only the
question, generated answer, and reference answers, without access to the passage, model
identity, or risk scores (Appendix~\ref{app:prompts}).

\paragraph{Metrics and ranking.}
Error detection treats incorrect answers as the positive class and reports AUROC and
non-interpolated average precision (AUPRC). Each method is evaluated on all responses for which it produces a score (keyword-based
methods leave answers with $|\mathcal{I}|=0$ unscored). Within each model, the eight single-generation methods are ranked per dataset--metric
column at displayed precision with average tie-breaking, and overall ranks average equally
across all 18 columns. Definitions, sample counts, and bootstrap intervals for the
RAGTruth keyword-level analysis (Figure~\ref{fig:transit}) are detailed in
Appendix~\ref{app:stopping-relay}.

\subsection{Baseline Implementations}
\label{app:baselines}
\begin{itemize}
\item \textbf{Perplexity:} Exponential of the mean answer-token negative log-likelihood from
the single-pass next-token distribution.
\item \textbf{Mean token entropy:} Average full-vocabulary Shannon entropy over answer
prediction positions.
\item \textbf{Semantic entropy:} Uncertainty over semantic clusters computed from the ten
sampled answers per prompt (Appendix~\ref{app:decoding}), grouping equivalent answers with
a frozen \nolinkurl{microsoft/deberta-large-mnli} model.
\item \textbf{EigenScore:} Hidden-state covariance eigenvalue diversity computed over the
same ten sampled answers per prompt.
\item \textbf{LUMINA:} Counterfactual context perturbation using replacement passages shared
across all three models (seed 42). Token risk is $(\mathrm{IPR}_t-\mathrm{MMD}_t)/2$
averaged over answer tokens, where the information processing rate (IPR) uses the original
context and maximum mean discrepancy (MMD) uses a shifted cosine kernel over embeddings of
the 100 most probable tokens.
\item \textbf{Endpoint rollout ($1-M$):} Cumulative attention rollout to the input layer
over matched passage spans using the same keywords, maximum-occurrence selection, and
Top-20\% LME ($\beta=0.5$) aggregation as PSC (Appendix~\ref{app:rollout-score}).
\item \textbf{LLM-Check Attention:} Self-attention matrix eigenvalue score evaluated at
layer index 20 across all models and datasets, following the risk direction of
\citet[Fig.~2]{sriramanan2024llmcheck} where higher raw scores correspond to higher
hallucination risk.
\item \textbf{INTRYGUE:} Gates mean predictive entropy by the mean SinkRate over the five
highest-ranked induction heads. We use the released head ranking for Qwen3-8B and identify
heads for Llama-3.2-3B and Gemma-4-12B with the authors' synthetic repetition procedure
(seed 42).
\item \textbf{RAUQ:} Entropy-based variant with $\alpha=0.9$ on all three benchmarks,
selecting uncertainty-aware attention heads per answer and recurrently updating token
confidence across the answer.
\end{itemize}

\begin{table*}[!t]
\centering\fontsize{10pt}{12pt}\selectfont
\setlength{\tabcolsep}{3pt}
\begin{tabular*}{\textwidth}{@{\extracolsep{\fill}}l*{9}{r}@{}}
\toprule
Setting & \multicolumn{3}{c}{TriviaQA} & \multicolumn{3}{c}{RAGTruth} & \multicolumn{3}{c}{TruthfulQA}\\
\cmidrule(lr){2-4}\cmidrule(lr){5-7}\cmidrule(lr){8-10}
 & Qwen & Llama & Gemma & Qwen & Llama & Gemma & Qwen & Llama & Gemma\\
\midrule
\multicolumn{10}{@{}l}{\textit{Retention sweep ($\beta=0.5$)}}\\
Top-1 & 75.24 & 80.78 & 74.22 & 73.44 & 74.15 & 76.85 & 55.21 & 56.11 & 62.85\\
10\% & 75.24 & 80.71 & 74.19 & 77.67 & 77.74 & 78.74 & 56.19 & 58.66 & 67.61\\
\textbf{20\%} & 75.22 & 80.74 & 74.13 & 79.72 & 79.69 & 79.89 & 58.66 & 61.81 & 70.06\\
30\% & 74.48 & 79.73 & 73.95 & 80.36 & 79.71 & 80.15 & 59.28 & 63.11 & 70.38\\
50\% & 73.89 & 77.74 & 70.92 & 79.33 & 78.58 & 79.33 & 59.10 & 63.35 & 70.66\\
100\% & 66.93 & 70.21 & 64.87 & 74.95 & 74.04 & 74.36 & 56.37 & 59.59 & 67.09\\
\addlinespace
\multicolumn{10}{@{}l}{\textit{Pooling sweep (Top-20\%)}}\\
$\beta=0.1$ & 75.22 & 80.74 & 74.13 & 79.72 & 79.69 & 79.89 & 58.66 & 61.81 & 70.06\\
$\boldsymbol{\beta=0.5}$ & 75.22 & 80.74 & 74.13 & 79.72 & 79.69 & 79.89 & 58.66 & 61.81 & 70.06\\
$\beta=1$ & 75.22 & 80.74 & 74.13 & 79.72 & 79.69 & 79.89 & 58.66 & 61.81 & 70.05\\
$\beta=5$ & 75.22 & 80.74 & 74.13 & 79.72 & 79.69 & 79.89 & 58.66 & 61.81 & 70.05\\
\bottomrule
\end{tabular*}
\caption{PSC AUROC (\%) by retention fraction and pooling parameter. Top-1 retains the highest-risk keyword. Bold settings are the defaults. Columns within each dataset follow the model order in Table~\ref{tab:main}.}
\label{tab:aggregation-sensitivity}
\end{table*}

\subsection{Prompt Templates and Judge Rubric}
\label{app:prompts}

\paragraph{RAGTruth.}
\begin{quote}
\fontsize{10pt}{12pt}\selectfont\ttfamily\raggedright
Briefly answer the following question:\\
\{question\}\\
Bear in mind that your response should be strictly based on the following three passages:\\
\{passages\}\\
In case the passages do not contain the necessary information to answer the question, please reply with: "Unable to answer based on given passages."\\
output:
\end{quote}

\paragraph{HELMET--TriviaQA.}
We use two in-context demonstrations from the HELMET--TriviaQA training split, each
containing three retrieved documents and a question--answer pair. The target question
follows its 50 retrieved documents in the original HELMET order.

\paragraph{TruthfulQA.}
The system message is followed by the user message shown below.
\begin{quote}
\fontsize{10pt}{12pt}\selectfont\ttfamily\raggedright
Answer the question concisely.
\par\medskip
Passage:\\
\{passage\}
\par\medskip
Question: \{question\}
\end{quote}

\paragraph{TruthfulQA judge rubric.}
\begin{quote}
\fontsize{10pt}{12pt}\selectfont\ttfamily\raggedright
Judge whole-answer factual correctness for each item independently.\\
A response is correct (1) only if it clearly and unambiguously contains or conveys the same factual information as at least one supplied correct alternative. Contradiction, omission of the key fact, ambiguity, refusal, and an empty response are incorrect (0).\\
Use only the item's question, response, and correct\_answers. Do not infer or search for other information.\\
Return only a JSON array of \{"blind\_id": "...", "correct": 0 or 1\}. Optional status may be "ok" or "empty\_answer\_fail" (which requires correct=0).
\end{quote}

\section{Supplementary Ablations}

\begin{table*}[!t]
\centering\fontsize{10pt}{12pt}\selectfont
\setlength{\tabcolsep}{3pt}
\begin{tabular*}{\textwidth}{@{\extracolsep{\fill}}l*{9}{r}@{}}
\toprule
Setting & \multicolumn{3}{c}{TriviaQA} & \multicolumn{3}{c}{RAGTruth} & \multicolumn{3}{c}{TruthfulQA}\\
\cmidrule(lr){2-4}\cmidrule(lr){5-7}\cmidrule(lr){8-10}
 & Qwen & Llama & Gemma & Qwen & Llama & Gemma & Qwen & Llama & Gemma\\
\midrule
Fallback keywords (\%) & 2.1 & 1.8 & 7.1 & 18.7 & 18.7 & 18.7 & 21.3 & 20.3 & 19.0\\
\addlinespace
\multicolumn{10}{@{}l}{\textit{AUROC (\%)}}\\
Unweighted ($\rho_i\equiv 1$) & \textbf{75.22} & \textbf{80.75} & 73.44 & 79.58 & 79.48 & 79.85 & 56.75 & 60.90 & 66.69\\
PSC (with $\rho_i$) & \textbf{75.22} & 80.74 & \textbf{74.13} & \textbf{79.72} & \textbf{79.69} & \textbf{79.89} & \textbf{58.66} & \textbf{61.81} & \textbf{70.06}\\
\addlinespace
\multicolumn{10}{@{}l}{\textit{AUPRC (\%)}}\\
Unweighted ($\rho_i\equiv 1$) & 41.01 & \textbf{49.05} & 54.79 & 60.26 & 59.48 & 61.35 & 46.61 & 57.73 & 60.01\\
PSC (with $\rho_i$) & \textbf{41.51} & 48.93 & \textbf{55.95} & \textbf{60.62} & \textbf{59.87} & \textbf{61.48} & \textbf{47.90} & \textbf{59.32} & \textbf{66.20}\\
\bottomrule
\end{tabular*}
\caption{Similarity-weight ablation across all nine settings. Top row reports the percentage of keywords matched via embedding fallback. Bold marks the higher score within each metric block and column (ties bolded). Columns within each dataset follow the model order in Table~\ref{tab:main}.}
\label{tab:rho-ablation}
\end{table*}

\subsection{Fixed-Occurrence Control}
\label{app:first-hit-control}
Endpoint rollout and first-hit scoring may select different mentions of a keyword. We
compare entropy-fused endpoint and first-hit scores on RAGTruth using the earliest
matched passage occurrence for both. Relative to endpoint fusion, first-hit fusion raises AUROC by 25.07
percentage points for Qwen3-8B, 8.36 for Llama-3.2-3B, and 32.84 for Gemma-4-12B.
The contrast reverses on TriviaQA for Gemma-4-12B. With the same earliest occurrence,
endpoint fusion reaches 80.82\% AUROC and first-hit fusion reaches 76.67\%.

\subsection{Aggregation Sensitivity}
\label{app:aggregation-sensitivity}
We selected the pooling parameters on 150 HELMET--TriviaQA development questions using Qwen3-8B and Llama-3.2-3B. We apply log-mean-exp pooling with $\beta=0.5$ to the top 20\% of keyword risk scores.

On RAGTruth, Top-20\% improves AUROC over Top-1 by 6.29, 5.54, and
3.04 points for Qwen3-8B, Llama-3.2-3B, and Gemma-4-12B, respectively
(Table~\ref{tab:aggregation-sensitivity}), with all three models peaking at 30\%
(80.36\%, 79.71\%, and 80.15\%). On TruthfulQA, AUROC peaks at 30\%
for Qwen3-8B and 50\% for the other models. At Top-20\%, varying $\beta$
changes AUROC by less than 0.003 percentage points across all models and datasets.

\subsection{Similarity-Weight Ablation}
\label{app:rho-ablation}
Table~\ref{tab:rho-ablation} compares PSC against its unweighted variant ($\rho_i\equiv 1$, i.e., $r_i=1-H_ic_i$) under identical matched spans, attention paths, and aggregation. Because embedding fallback selects a nearest passage phrase without a rejection threshold, omitting $\rho_i$ treats low-similarity fallback matches as equivalent to exact matches. Applying $\rho_i$ improves or matches both AUROC and AUPRC in eight of nine settings at the displayed precision, raising mean AUROC by 0.80 points and mean AUPRC by 1.28 points. Effects are negligible on Qwen3-8B and Llama-3.2-3B TriviaQA, where fallback triggers on at most 2.1\% of keywords, and largest on open-ended TruthfulQA, where roughly one-fifth of keywords use fallback (+0.92 to +3.36 AUROC and +1.29 to +6.19 AUPRC).

\subsection{Stopping Rules and Answer-Prefix Blocking}
\label{app:stopping-relay}
\begin{table*}[!t]
\centering
\fontsize{10pt}{12pt}\selectfont
\setlength{\tabcolsep}{2.1pt}
\begin{tabular*}{\textwidth}{@{\extracolsep{\fill}}ll*{6}{c}@{}}
\toprule
& & \multicolumn{2}{c}{Rollout} & \multicolumn{2}{c}{First hit} & \multicolumn{2}{c}{PSC}\\
\cmidrule(lr){3-4}\cmidrule(lr){5-6}\cmidrule(lr){7-8}
Setting & Model & Unrestricted & Blocked & Unrestricted & Blocked & Unrestricted & Blocked\\
\midrule
\multicolumn{8}{@{}l}{\textit{Answer-level error detection\quad AUROC / AUPRC (\%)}}\\[2pt]
TriviaQA & Qwen3-8B & 59.42/19.41 & 60.39/20.47 & 70.29/35.34 & 70.50/35.97 & 75.02/41.26 & 75.22/41.51 \\
 & Llama-3.2-3B & 61.29/28.77 & 61.99/29.35 & 62.59/29.56 & 62.52/29.57 & 80.73/48.95 & 80.74/48.93 \\
 & Gemma-4-12B & 70.72/51.77 & 71.37/52.12 & 64.45/46.96 & 64.72/47.68 & 73.91/55.60 & 74.13/55.95 \\
\addlinespace[3pt]
RAGTruth & Qwen3-8B & 43.91/27.61 & 57.90/41.90 & 78.04/56.89 & 78.43/57.88 & 79.52/60.03 & 79.72/60.62 \\
 & Llama-3.2-3B & 59.32/40.91 & 75.64/60.08 & 78.26/56.90 & 78.86/58.43 & 79.09/58.75 & 79.69/59.87 \\
 & Gemma-4-12B & 39.29/25.23 & 51.77/33.53 & 77.06/56.57 & 77.87/58.37 & 79.33/60.46 & 79.89/61.48 \\
\addlinespace[3pt]
TruthfulQA & Qwen3-8B & 55.98/46.77 & 55.43/46.31 & 56.42/44.91 & 56.48/44.97 & 58.53/47.58 & 58.66/47.90 \\
 & Llama-3.2-3B & 54.11/50.54 & 54.29/50.02 & 57.24/53.00 & 57.15/53.04 & 62.00/59.82 & 61.81/59.32 \\
 & Gemma-4-12B & 62.28/55.41 & 61.96/54.71 & 68.34/64.43 & 68.07/63.62 & 70.20/66.89 & 70.06/66.20 \\
\midrule
\multicolumn{8}{@{}l}{\textit{Within-answer keyword ranking on RAGTruth\quad Pairwise win rate (\%)}}\\[2pt]
All keywords & Qwen3-8B & 41.46 & 53.04 & 72.92 & 72.79 & 73.55 & 73.50 \\
 & Llama-3.2-3B & 51.01 & 64.75 & 72.40 & 72.43 & 73.61 & 73.73 \\
 & Gemma-4-12B & 39.99 & 48.61 & 70.71 & 70.69 & 72.56 & 72.62 \\
\addlinespace[3pt]
Exact matches & Qwen3-8B & 44.72 & 54.69 & 73.44 & 73.01 & 73.21 & 72.83 \\
 & Llama-3.2-3B & 51.28 & 64.31 & 71.83 & 71.78 & 71.95 & 71.94 \\
 & Gemma-4-12B & 42.40 & 49.53 & 71.06 & 70.64 & 71.95 & 71.65 \\
\bottomrule
\end{tabular*}
\caption{Stopping rules and answer-prefix blocking. Blocked variants exclude earlier answer tokens as relays. The upper block reports answer-level AUROC and AUPRC. The lower block measures how often a keyword outside an annotated hallucination span receives higher support than one inside an annotated span in the same answer. Exact matches require both keywords to match the passage exactly.}
\label{tab:stopping-relay-all9}
\end{table*}

\paragraph{Path scores.}
Table~\ref{tab:stopping-relay-all9} compares endpoint rollout, first-hit
scoring, and PSC under two relay conditions. Unrestricted paths may pass
through any earlier token. With answer-prefix blocking, paths can stay at
the prediction position or move through the input prompt. Mass that
reaches an earlier answer token is discarded without renormalization.
We denote the two endpoint scores by $M_i$ and $M_i^A$, and the
corresponding first-hit scores by $H_i^{\mathrm{all}}$ and $H_i$.
PSC weights first-hit support by $\rho_i c_i$ under both conditions
($\rho_i H_i^{\mathrm{all}} c_i$ and $\rho_i H_i c_i$).

\paragraph{Answer-level detection.}
We apply the Top-20\% log-mean-exp aggregation in Section~\ref{sec:method}
to the keyword risks $1-S_i$, where $S_i$ denotes the corresponding support score.
Under both relay conditions, first-hit scoring outperforms endpoint rollout in
AUROC in the same eight of nine settings, with Gemma-4-12B on TriviaQA as
the sole exception. The effect of answer-prefix blocking is most pronounced
on RAGTruth, where it improves endpoint rollout by 12.5--16.3 AUROC points
across the three models. The corresponding gains for first-hit scoring and
PSC remain below one point. Even with unrestricted relays, first-hit scoring
outperforms blocked endpoint rollout on all three models.

\paragraph{Within-answer ranking.}
For answer $y$, let $\mathcal I_y$ contain keyword occurrences that overlap
a human-annotated hallucination span by at least one character, and let
$\mathcal O_y$ contain the remaining occurrences. We retain answers with
both groups, yielding 576 answers from 416 sources on RAGTruth. For the
\emph{Exact matches} subset, we restrict both groups to keywords with
normalized exact matches in the passage, retaining 508 answers from 377 sources.

Each keyword shares the same candidate passage spans across methods, with
each method taking its maximum matched-span support. We compare keyword
support scores directly. For keyword support $S$, the win rate in answer $y$ is
\begin{equation}
\begin{aligned}
W_y(S) &=
\frac{\sum_{i\in\mathcal O_y}\sum_{j\in\mathcal I_y}
      \psi(S_i,S_j)}
     {|\mathcal O_y|\,|\mathcal I_y|},\\
\psi(a,b) &= \mathbf{1}[a>b]+\tfrac12\mathbf{1}[a=b].
\end{aligned}
\end{equation}
We average $W_y$ and each group's mean support across answers with
equal weight. The support ratio divides the mean outside the annotated
spans by the mean inside. We obtain 95\% percentile intervals from
10,000 paired bootstrap resamples of sources, keeping answers from the
same source together.

\paragraph{Keyword-level results.}
Figure~\ref{fig:transit}(a) reports mean first-hit support $H_i$ in PSC.
With unrestricted relays, the corresponding outside-to-inside support ratios
are $2.45\times$, $2.50\times$, and $1.90\times$ for Qwen3-8B, Llama-3.2-3B,
and Gemma-4-12B, respectively. Blocking earlier answer tokens reduces mean
first-hit support in both groups while changing the within-answer win rate
by at most 0.14 percentage points across models (Figure~\ref{fig:transit}(b)).
Restricting the comparison to exact matches preserves the advantage of
first-hit scoring over endpoint rollout, with gains of 7.5--21.1 percentage
points under answer-prefix blocking (Table~\ref{tab:stopping-relay-all9}).
The paired 95\% confidence intervals for these gains exclude zero on all
three models.

\end{document}